\documentclass{article}

\usepackage[preprint]{icwm}

\usepackage[utf8]{inputenc}
\usepackage[T1]{fontenc}
\usepackage{amsmath,amssymb,amsfonts}
\usepackage{graphicx}
\usepackage{booktabs}
\usepackage{multirow}
\usepackage{enumitem}
\usepackage{nicefrac}
\usepackage{microtype}
\usepackage{xcolor}
\usepackage{url}
\usepackage{hyperref}

\setlist[itemize]{leftmargin=1.3em,itemsep=1.0pt,topsep=1.5pt,parsep=0pt}
\setlist[enumerate]{leftmargin=1.4em,itemsep=1.0pt,topsep=1.5pt,parsep=0pt}

\hypersetup{
  colorlinks=true,
  linkcolor=blue!55!black,
  citecolor=blue!55!black,
  urlcolor=blue!55!black
}

\newcommand{\R}{\mathbb{R}}
\newcommand{\E}{\mathbb{E}}
\newcommand{\Ind}{\mathbb{I}}
\newcommand{\tauRtwo}{\tau_{\mathrm{R2}}}
\newcommand{\PV}{\mathrm{PV}}
\newcommand{\loc}{\texttt{loc97}}
\newcommand{\tel}{\texttt{tel\_full}}

\title{When Do World Models Get ``What If'' Right? Auditing Self-Imagined Interventions\\via Checkpoint-Forked Rung-2 CATE}

\author{%
  Junichiro Niimi \\
  Faculty of Business Management \\
  Meijo University \\
  Nagoya, Japan \\
  \texttt{jniimi@meijo-u.ac.jp}
}

\begin{document}

\maketitle

\begin{abstract}
World models aim to simulate ``what if'' futures under interventions, yet standard benchmarks grade only \emph{factual} trajectories---missing models that forecast realized paths accurately while misjudging unforeseen exogenous interventions.
We introduce a \emph{checkpoint-forked Rung-2 CATE} audit for model-in-the-loop agents: freezing a pretrained agent's environment state, internal state, observation context, and RNG at step $t$, we fork paired futures under exogenous $W_t \in \{0,1\}$ across disjoint seeds---paired with calibrated reference forks and forced-action probes---to grade the agent's \emph{own} zero-shot imagined effect $\hat{\tau}_{\mathrm{self}}$ against coupling-invariant interventional ground truth $\tauRtwo$.
Across 30 market POMDP planning world models and 140 symbolic \texttt{Crafter} agents spanning three exogenous grants, we uncover three failures invisible to factual evaluation:
(1)~\emph{Performative concealment:} pessimistic models match calibrated ones factually and top policy-coupled self-fork MAE ($0.23$ vs.\ $1.13$), yet hide $+1.97$ \emph{Latent Regret} behind inaction; forcing redemption exposes a $12\times$ model error jump without any reference agent.
(2)~\emph{Rung-1/2 critic sign reversal:} under a free pickaxe grant, \textbf{120/120 agents predict $\Delta V<0$} despite 120/120 positive raw reward CATE ($+0.30$); causal observation interventions prove a step clock has zero effect, whereas explicit achievement flags eliminate the flip yet stop at zero from positivity violation, while observation re-projection tames 1-step latent rollout drift.
(3)~\emph{Availability $\neq$ calibration:} observation anchoring preserves rare moderators for post-hoc probing yet fails to prevent $\Delta V$ sign reversal on the same agents.
\end{abstract}

\section{Introduction}
\label{sec:intro}

A core promise of world models is simulating \emph{what would happen if} an agent took a different course or received an external intervention \citep{ha2018worldmodels,hafner2020dreamer,hafner2025dreamerv3}.
Yet standard benchmarks grade world models almost exclusively on \emph{factual} trajectories---1-step prediction, next-frame accuracy, or open-loop rollouts along realized paths.
Factual metrics cannot detect model-in-the-loop agents whose world models, value heads, or planners misjudge an unforeseen exogenous intervention introduced post-training (e.g., a promotional voucher, item grant, or policy shift \citep{niimi2026threeinone,kim2026lookback,zhou2026clwm}).
Human regret lacks a reality check because we never observe both futures from the same instant; in deterministic-replay environments, frozen pretrained agents allow us to grade an agent's own imagined ``what if'' directly against reality.

Following Pearl's causal hierarchy \citep{pearl2009causality}, we audit informal ``what if'' counterfactual queries via coupling-invariant \textbf{Rung-2 (interventional) CATE} rather than coupling-dependent Rung-3 individual counterfactuals.
At eligible step $t$ of a frozen pretrained agent, we snapshot the joint 4-tuple $\mathcal{C}_t = (s_t^{\mathrm{world}}, b_t, o_t, \omega_t)$ of environment state, internal state, observation context, and RNG, and fork paired trajectories under exogenous $W_t=1$ vs.\ $W_t=0$ across $K$ disjoint future seeds.
Because our audit target is the \emph{model-in-the-loop agent}---where learned world models, value functions, and policies interact in closed loop---we pair policy-coupled self-forks $\tauRtwo^{\mathrm{self}}(\mathcal{C}_t)$ with both held-out calibrated reference forks $\tauRtwo^{\mathrm{ref}}(\mathcal{C}_t)$ (measuring missed opportunity) and model-only forced-action probes (exposing world-model error without a reference agent), while separately auditing \emph{critic calibration}, \emph{dynamics rollouts}, and \emph{representation availability} inside $b_t$.

We investigate three questions across a belief-driven market POMDP (30 planning world models, $3{,}000$ checkpoints) and symbolic \texttt{Crafter} \citep{hafner2022crafter} (120 core + 20 mechanism agents, $93{,}600$ total checkpoints, and a 40-run offline diagnostic):
\begin{enumerate}
  \item \textbf{RQ1 (Model Bias vs.\ Policy Inaction):} How do optimistic vs.\ pessimistic priors distort policy-coupled self-fork calibration, and how do reference forks and forced-action probes unmask hidden error?
  \item \textbf{RQ2 (Critic Sign Reversal \& Rollout Drift):} When do zero-shot critics ($\Delta V$) and 1-step world-model rollouts fail on unforeseen grants, and what causal mechanism drives sign reversal?
  \item \textbf{RQ3 (Availability vs.\ Calibration):} Does preserving rare moderators via observation anchoring suffice for calibrated self-imagination, or are availability and calibration separable?
\end{enumerate}

\paragraph{Contributions.}
\begin{itemize}
  \item \textbf{Checkpoint-forked Rung-2 audit (Section~\ref{sec:method}):} Bit-exact 4-tuple forking separating policy-coupled self-forks, reference forks (\emph{Latent Regret}), model-only forced-action probes, and 3-tier \emph{Representation Availability}.
  \item \textbf{Performative concealment vs.\ forced exposure (Section~\ref{sec:stage1}):} Across 30 planning world models ($r_{\mathrm{SB}}=0.928$), pessimistic \emph{Bust} tops self-fork MAE ($0.23$) while hiding $+1.97$ Latent Regret ($p=7.3\times 10^{-11}$); forcing redemption jumps Bust's model MAE $12\times$ to $2.79$ without any reference agent.
  \item \textbf{Critic sign reversal, causal mechanism, and rollout drift (Sections~\ref{sec:crafter_rung}--\ref{sec:crafter_rollout}):} 120/120 agents predict $\Delta V<0$ ($-0.096$) vs.\ 120/120 positive raw reward CATE ($+0.300$); \texttt{+Clock} does nothing ($p=0.965$), whereas \texttt{+Clock+Ach} eliminates the flip ($-0.001, p=1.6\times 10^{-9}$) yet stops at zero from positivity violation; \texttt{Obs20} tames 1-step latent rollout drift $2.1\text{--}13.4\times$.
  \item \textbf{Availability $\neq$ calibration (Section~\ref{sec:crafter_avail}):} Observation anchoring preserves rare moderators ($p<10^{-10}$, difference-in-differences $p_{\mathrm{MW}}\le 3.7\times 10^{-5}$) yet fails to cure zero-shot $\Delta V$ sign reversal on the same agents.
\end{itemize}

\section{Related Work}
\label{sec:related}

\paragraph{Counterfactual RL, self-confirming beliefs, and causal confusion.}
Counterfactual RL has primarily studied \emph{endogenous agent actions} $a_t$ for policy search \citep{buesing2019woulda}, Gumbel-Max off-policy evaluation \citep{oberst2019counterfactual}, hindsight credit assignment \citep{mesnard2021counterfactual}, and variance reduction \citep{kim2026lookback}.
\citet{zhou2026clwm} analyze \emph{counterfactual collapse} in perceptual world models that alias distinct \emph{endogenous actions} under partial observability.
Our work studies a complementary regime: auditing frozen model-in-the-loop agents under \emph{unforeseen exogenous interventions} $W_t \in \{0,1\}$ \citep{niimi2026threeinone}.
Our two empirical failure modes connect world-model auditing to classic interactive-learning pathologies: Stage~1's self-fulfilling pessimism instantiates \emph{self-confirming equilibrium} \citep{fudenberg1993selfconfirming} and \emph{performative prediction} \citep{perdomo2020performative}, where an agent's own inaction conceals off-path world-model error from both factual and naive self-fork metrics; Stage~2's Rung-1/2 sign reversal extends \emph{causal confusion} \citep{dehaan2019causalconfusion} and \emph{sequence-model delusions} \citep{ortega2021delusions} from imitation/sequence policies to RL/world-model critics evaluated under exogenous state grants.

\paragraph{World-model objectives, JEPA, and causal benchmarks.}
World models span observation-reconstructive models \citep{ha2018worldmodels,hafner2020dreamer,hafner2025dreamerv3}, reward/value-driven dynamics \citep{schrittwieser2020muzero,grimm2020value,zhang2021dbc}, self-predictive RL such as SPR \citep{schwarzer2021spr,ni2024selfpred,voelcker2024selfpred}, and joint-embedding predictive architectures (JEPA) \citep{lecun2022jepa,bardes2022vicreg,assran2023ijepa,hauri2026dreamercdp}.
Recent pixel-level JEPA world models---\textbf{LeWorldModel} \citep{maes2026lewm} and \textbf{LeWAM} \citep{fu2026lewam}---achieve stable end-to-end training via Sketched Isotropic Gaussian Regularization (SIGReg) without EMA or reconstruction, while \citet{voelcker2024selfpred} and \citet{hegde2026lewam} highlight filtering visual ``distractors'' as a strength (with \citet{hegde2026lewam} showing via linear probes that JEPA latents ignore distractors better than reconstructive world-action models, and \citet{hauri2026dreamercdp} matching reconstructive gameplay on \texttt{Crafter}).
Under unforeseen exogenous interventions, however, \emph{training-time distractors become audit-time causal moderators}---and even anchored representations still fail zero-shot via Rung-1 confounding.
Rather than static RAM probing \citep{anand2019atariari} or parametric DGP benchmarks for observational CATE \citep{robins1986gcomp,shalit2017tarnet,bica2020crn,melnychuk2022ct,kennedy2023dr} and sensitivity bounds \citep{tan2006distributional,kallus2018confounding,miao2018proxy,dorn2023sharp} (Appendix~\ref{app:obs}), we audit deterministic simulators \citep{chevalier2023minigrid,ahmed2021causalworld,hafner2022crafter,delfosse2024hackatari} via bit-exact checkpoint forking.

\section{Auditing Self-Imagined Interventions via Rung-2 CATE Forking}
\label{sec:method}

\begin{figure}[t]
  \centering
  \includegraphics[width=0.80\linewidth]{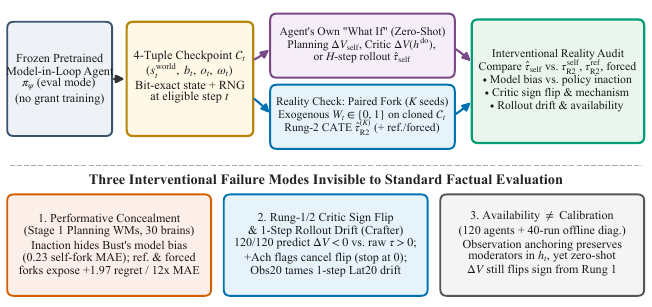}
  \caption{Checkpoint-forked Rung-2 CATE audit of model-in-the-loop agents. From frozen 4-tuple $\mathcal{C}_t$, we compare the agent's \emph{own} zero-shot ``what if'' estimate $\hat{\tau}_{\mathrm{self}}$ against $K$-seed paired forks $\hat{\tau}_{\mathrm{R2}}^{(K)}$, held-out calibrated reference forks $\tauRtwo^{\mathrm{ref}}$, and model-only forced-action probes.}
  \label{fig:framework}
\end{figure}

\paragraph{Frozen agents, 4-tuple checkpointing, and Rung-2 CATE.}
Consider an agent $\psi$ pretrained to maximize task return with zero exposure to exogenous interventions, then \emph{frozen} (\texttt{eval} mode): at step $t$, it receives partial observation $o_t$, updates internal state $b_t = f_\psi(b_{t-1}, o_t, a_{t-1})$, and acts via $a_t \sim \pi_\psi(\cdot \mid b_t)$.
At eligible step $t$, an external Director applies binary intervention $W_t \in \{0,1\}$ modifying environment state without overriding $a_t$.
We snapshot the joint 4-tuple $\mathcal{C}_t = (s_t^{\mathrm{world}}, b_t, o_t, \omega_t)$ (Figure~\ref{fig:framework}), enforcing (i)~bit-exact control replay under $(W_t=0, \omega_t)$ and (ii)~hierarchical disjoint seeding via \texttt{SeedSequence.spawn}, injecting $K$ independent future seeds $\omega^{(1)},\dots,\omega^{(K)}$ in-place into every simulator RNG.
Our ground-truth estimand is the coupling-invariant \textbf{Rung-2 (Level-2) interventional CATE} \citep{pearl2009causality}:
\begin{equation}
  \tauRtwo^{\mathrm{self}}(\mathcal{C}_t)
  = \E\!\bigl[Y_{t+1:t+H}(1) - Y_{t+1:t+H}(0) \;\big|\; \mathcal{C}_t\bigr],
  \qquad
  \hat{\tau}_{\mathrm{R2}}^{(K)}
  = \frac{1}{K}\sum_{k=1}^{K}\bigl(Y^{(k)}(1) - Y^{(k)}(0)\bigr),
  \label{eq:r2_cate}
\end{equation}
audited via full-$K$ Spearman--Brown split-half reliability $r_{\mathrm{SB}} = 2r_{\mathrm{half}}/(1+r_{\mathrm{half}})$.
In Stage~2 we report \emph{both} achievement-excluded $Y$ (removing any reward mechanically tied to the granted item) and \emph{raw unmodified} environment return $Y_{\mathrm{raw}}$ so estimand accounting cannot confound critic comparisons.

\paragraph{Decoupling model error from policy response: Reference Forks and Forced-Action Probes.}
At the exact same $\mathcal{C}_t$, we query the agent's \emph{own} zero-shot estimate $\hat{\tau}_{\mathrm{self}}(\mathcal{C}_t)$ with zero external CATE training: internal Bellman planning differences (Stage~1), critic value differences $\Delta V = V(h_t^{\mathrm{do}(W=1)}) - V(h_t^{\mathrm{ctrl}})$ (Stage~2), or $H$-step closed-loop world-model rollouts $\hat{G}_{\mathrm{img}}^{(1)}(H) - \hat{G}_{\mathrm{img}}^{(0)}(H)$.
Because $\tauRtwo^{\mathrm{self}}(\mathcal{C}_t)$ embeds how $\pi_\psi$ itself responds to $W_t=1$, a pessimistic agent that refuses to use an intervention drives $\tauRtwo^{\mathrm{self}} \to 0$, making its policy-coupled \emph{Self-Fork MAE} $|\hat{\tau}_{\mathrm{self}} - \tauRtwo^{\mathrm{self}}|$ artificially tiny.
We unmask this performative concealment in two complementary ways:
(1)~forking a strictly disjoint calibrated reference agent $\psi_{\mathrm{ref}}$ (replayed over the identical pre-$t$ history) from the same $\mathcal{C}_t$ and seeds $\omega^{(1:K)}$, defining \textbf{Latent Regret}:
\begin{equation}
  \mathrm{Regret}_{\mathrm{lat}}(\mathcal{C}_t)
  = \tauRtwo^{\mathrm{ref}}(\mathcal{C}_t) - \tauRtwo^{\mathrm{self}}(\mathcal{C}_t);
  \label{eq:latent_regret}
\end{equation}
and (2)~\textbf{model-only forced-action probes} $\mathrm{do}(W_t=1, \mathrm{redeem})$, which force the agent to execute the intervention target once before resuming $\pi_\psi$ and compare the world model's own forced-visit / claim-value prediction directly against realized returns---\emph{exposing model error without any reference agent}.

\paragraph{Separating Representation Availability from Interventional Calibration.}
To distinguish missing features in $b_t$ from misread value/dynamics heads, we pair zero-shot calibration ($\hat{\tau}_{\mathrm{self}}$ vs.\ $\tauRtwo$) with leak-free 3-tier \emph{Representation Availability} auditing: Tier~1 non-visual telemetry $O_{\le t}$ (\tel), Tier~2 frozen internal state $b_t$ ($h_t$ aligned to the consumed frame), and Tier~3 physical world state $s_t^{\mathrm{world}}$ (including the immediate $9\times 7$ local semantic grid \loc).
Via 5-fold out-of-fold probes, we report $R^2(h)$, screen-adjusted $R^2(h)-R^2(\loc)$, and constant-policy-normalized targeting gain $\PV_{\mathrm{norm}}^{c}(\hat{\tau}) = (\PV_c(\hat{\tau}) - \PV_c^{\mathrm{const}}) / (\PV_c^{\mathrm{oracle}} - \PV_c^{\mathrm{const}})$ where $\PV_c(\hat{\tau}) = \E[\Ind(\hat{\tau}>c)(\tauRtwo - c)]$, $\PV_c^{\mathrm{const}} = \max(0, \E[\tauRtwo - c])$, and break-even $c_{\mathrm{br}} = \E[\tauRtwo]$.
The statistical unit is always the \textbf{independently trained agent} ($n=10$/era in Stage~1; $n=20$/arm in Stage~2; $n=10$/condition in mechanism tests).

\section{Stage 1: Performative Concealment vs.\ Model-Only Exposure}
\label{sec:stage1}

\paragraph{Domain and 30 era-trained planning world models.}
To isolate how world-model priors interact with closed-loop planning (RQ1), we use \texttt{MultiCycleMarketEnv}, a $9\times 9$ multi-cycle market POMDP (36 steps/episode, slip $p=0.08$) with three shops: $A$ (safe baseline), $B$ (hidden safety $z_b\in\{0,1\}$), and $V$ (promotional shop unlocked by exogenous voucher $W_t=1$, yielding high positive return + loyalty bonus if $z_v=1$ and poor return + fatigue if $z_v=0$).
Before visiting shop $V$, the agent alone receives a noisy private flyer ($90\%$ accuracy in live deployment, where $P(z_v=1)=0.45$, $P(z_b=1)=0.50$) excluded from external telemetry $O_{\le t}$.
We train \textbf{30 independent neural planning world-model brains} ($n=10$/regime) under a single-factor manipulation: all non-promotional statistics ($P_{\mathrm{train}}(z_b=1)=0.50$, flyer accuracies $0.85/0.75$) are held \emph{identical} across all 30 brains, varying only historical promo quality $P_{\mathrm{train}}(z_v=1)$ (\emph{Boom} $[0.80,0.90]$, \emph{Balanced} $[0.40,0.50]$, \emph{Bust} $[0.05,0.14]$), plus one disjoint reference brain trained on the live deployment distribution ($P(z_v=1)=0.45$, flyer acc $0.90$).
Each brain learns transition dynamics $\hat{T}_\psi(s'\mid s,a)$, a 32-dim GRU belief filter $f_\psi$, and a reward-value MLP $\hat{R}_\psi$ predicting 8-step claim returns; a 14-step Bellman planner ($\gamma=0.94$) reads $h_t$ strictly through a 2-scalar decoded belief bottleneck $(p_{\mathrm{safe},B}, p_{\mathrm{good},V}) = \sigma(W_{\mathrm{dec}}h_t)$.
We audit all 30 brains across $N=100$ checkpoints/brain ($3{,}000$ checkpoints, $H=20$, $\gamma=0.94$, $K=24$ paired seeds; mean $r_{\mathrm{SB}} = 0.928$), plus our model-only forced-redemption probe ($K=12$ paired seeds on the same 30 brains).

\begin{figure}[t]
  \centering
  \includegraphics[width=0.84\linewidth]{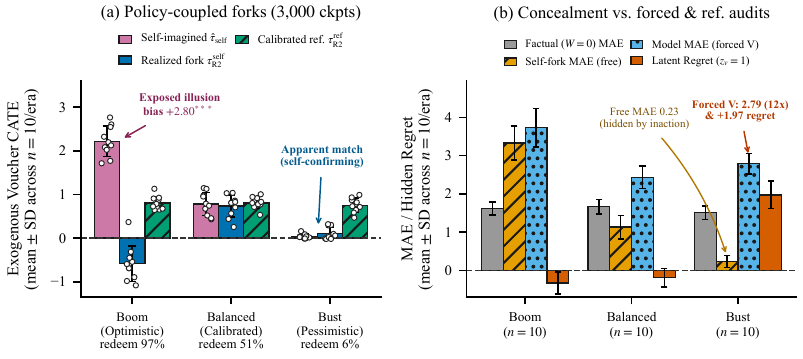}
  \caption{Stage~1 audit across 30 planning world models ($n=10$/era, $3{,}000$ checkpoints, $r_{\mathrm{SB}}=0.928$). (a)~Policy-coupled forks: Boom's optimism is exposed by negative realized returns ($+2.22$ vs.\ $-0.59$), whereas Bust's refusal to redeem ($6\%$) makes its pessimism self-confirming ($+0.04$ vs.\ $+0.11$). (b)~Performative concealment vs.\ unmasking: Bust wins naive self-fork MAE ($0.23$), yet forcing redemption ($\mathrm{do}(W=1,\mathrm{force\ }V)$) jumps its model MAE $12\times$ to $2.79$ (restoring Balanced \#1, $2.43$) and reference forks expose $+1.97$ Latent Regret ($p=7.3\times 10^{-11}$).}
  \label{fig:stage1}
\end{figure}

\begin{table}[t]
  \caption{Stage~1 policy-coupled vs.\ model-only forced-redemption audit across 30 era-trained planning world models ($n=10$/era, $3{,}000$ checkpoints, $\gamma=0.94$). Means $\pm$ SD across $n=10$ brains/era.}
  \label{tab:stage1_30}
  \centering
  \resizebox{\linewidth}{!}{%
  \begin{tabular}{lcccc}
    \toprule
    \textbf{Metric ($n=10$ independent brains/era)} & \textbf{Boom (Optimistic)} & \textbf{Balanced (Calibrated)} & \textbf{Bust (Pessimistic)} & \textbf{3-Era ANOVA $p$} \\
    \midrule
    Factual ($W=0$) correlation $r$ / MAE & $+0.648$ / $1.616$ & $+0.658$ / $1.663$ & $+0.682$ / $1.505$ & $0.641$ / $0.157$ (n.s.) \\
    Voucher redemption rate (under free $W=1$) & $96.9\% \pm 3.8\%$ & $50.7\% \pm 7.5\%$ & $5.7\% \pm 5.8\%$ & $4.1\times 10^{-23}$ \\
    \midrule
    \multicolumn{5}{l}{\textit{Policy-coupled self-fork $\mathrm{do}(W=1)$ (agent freely decides whether to redeem; $K=24$, $r_{\mathrm{SB}}=0.928$):}} \\
    Self-imagined $\hat{\tau}_{\mathrm{self}}$ / Realized fork $\tauRtwo^{\mathrm{self}}$ & $+2.22$ / $-0.59$ & $+0.78$ / $\mathbf{+0.73}$ & $+0.04$ / $+0.11$ & $1.2\times 10^{-16}$ / $5.4\times 10^{-10}$ \\
    Self-fork bias / \textbf{Self-fork MAE} $|\hat{\tau}_{\mathrm{self}}-\tauRtwo^{\mathrm{self}}|$ & $+2.80$ / $3.327$ & $+0.05$ / $1.129$ & $-0.07$ / $\mathbf{0.232}$ & $1.0\times 10^{-14}$ / $6.0\times 10^{-18}$ \\
    $z_v=1$ (good): \textbf{Hidden Latent Regret} ($\tauRtwo^{\mathrm{ref}}-\tauRtwo^{\mathrm{self}}$) & $-0.332 \pm 0.284$ & $-0.198 \pm 0.244$ & $\mathbf{+1.972 \pm 0.357}$ & $1.5\times 10^{-16}$ \\
    Total realizable regret vs.\ ref.\ ($\tauRtwo^{\mathrm{ref}}-\tauRtwo^{\mathrm{self}}$) & $+1.390 \pm 0.293$ & $\mathbf{+0.075 \pm 0.197}$ & $+0.644 \pm 0.169$ & $2.2\times 10^{-12}$ \\
    \midrule
    \multicolumn{5}{l}{\textit{Model-only forced-redemption probe $\mathrm{do}(W=1, \mathrm{force\ }V)$ (no reference agent needed; $K=12$):}} \\
    \textbf{Forced-V CATE MAE} / $z_v=1$ forced bias & $3.727$ / $-0.31$ & $\mathbf{2.432}$ / $-1.66$ & $2.787$ / $\mathbf{-4.36}$ & $6.2\times 10^{-8}$ / $3.0\times 10^{-15}$ \\
    Direct $\hat{R}_\psi(\text{Shop }V)$ \textbf{MAE} / overall bias (vs.\ 8-step) & $4.432$ / $+3.83$ & $\mathbf{3.043}$ / $\mathbf{-0.11}$ & $3.591$ / $\mathbf{-2.83}$ & $4.3\times 10^{-6}$ / $1.1\times 10^{-16}$ \\
    Direct $\hat{R}_\psi(\text{Shop }V)$ bias on $z_v=1$ / $z_v=0$ & $-0.68$ / $\mathbf{+7.20}$ & $-3.25$ / $+2.87$ & $\mathbf{-7.27}$ / $+0.65$ & $1.1\times 10^{-19}$ / $2.2\times 10^{-17}$ \\
    \bottomrule
  \end{tabular}}
\end{table}

\paragraph{Finding 1: Policy inaction conceals world-model bias; reference forks and forced redemption both unmask it.}
Table~\ref{tab:stage1_30} and Figure~\ref{fig:stage1} separate three layers cleanly:
\begin{itemize}
  \item \textbf{Factual baseline (blind by construction) and policy-coupled inversion:} Because non-promotional market statistics are held identical across eras and $W=0$ never touches shop $V$, all three regimes are statistically indistinguishable on factual trajectories ($r=0.648\text{--}0.682, p=0.641$; MAE $1.505\text{--}1.663, p=0.157$; reference opportunity on $z_v=1$ is likewise matched: $\tauRtwo^{\mathrm{ref}} \in [+2.18, +2.26], p=0.695$). Crucially, grading $\hat{\tau}_{\mathrm{self}}$ against each brain's own policy-coupled fork $\tauRtwo^{\mathrm{self}}$ actively \emph{inverts} model quality, ranking pessimistic \emph{Bust} \#1 on Self-Fork MAE ($0.232$ vs.\ $1.129$ Balanced, $d=-3.68, p_{\mathrm{Holm3}}=1.5\times 10^{-6}$; vs.\ $3.327$ Boom, $p_{\mathrm{Holm3}}=8.6\times 10^{-10}$).
  \item \textbf{Self-confirming concealment vs.\ Latent Regret:} \emph{Boom} imagines $+2.22$ and redeems $96.9\%$ ($94.8\%$ on $z_v=0$), exposing its illusion via negative realized returns ($\tauRtwo^{\mathrm{self}}=-0.59$, total regret $+1.390, p_{\mathrm{Holm3}}=9.6\times 10^{-9}$). Conversely, \emph{Bust} imagines $+0.04$ and ignores $94.3\%$ of vouchers ($89.1\%$ on $z_v=1$), driving its own $\tauRtwo^{\mathrm{self}}$ to $+0.11$ ($+0.27$ on $z_v=1$)---a world-model instantiation of self-confirming equilibrium \citep{fudenberg1993selfconfirming} and performative stability \citep{perdomo2020performative}. Reference forks on the exact same $z_v=1$ checkpoints expose \textbf{$+1.972\pm 0.357$ Hidden Latent Regret} in \emph{Bust} (vs.\ $-0.198$ Balanced, $d=+7.09, p_{\mathrm{Holm3}}=7.3\times 10^{-11}$, zero overlap; total regret $+0.644, p_{\mathrm{Holm3}}=4.1\times 10^{-6}$).
  \item \textbf{Model-only forced redemption (no reference agent needed):} When we decouple model predictions from policy inaction via $\mathrm{do}(W=1,\mathrm{force\ }V)$, \emph{Bust}'s apparent calibration collapses immediately: its Forced-V CATE MAE jumps \textbf{$12.2\times$} ($0.229 \to 2.787$, worse than Balanced $2.432, d=+1.26, p_{\mathrm{Holm3}}=0.012$; $z_v=1$ bias $-4.36$), and its direct neural claim-value head $\hat{R}_\psi(\text{Shop }V)$ exhibits severe negative bias ($-2.83$ overall, $-7.27$ on $z_v=1$ vs.\ Balanced $-0.11$ overall, MAE $3.043$ vs.\ Bust $3.591, p_{\mathrm{Holm3}}=0.0073$, Boom $4.432, p_{\mathrm{Holm3}}=1.1\times 10^{-4}$). Thus, \emph{Bust}'s world model is genuinely miscalibrated, and policy inaction alone hides it from naive self-fork audits.
\end{itemize}
Natural belief swaps on the same 30 brains confirm dynamic belief mediation (Balanced $n=10$: $+1.78\pm 0.84$ on $z_v=1, p=8.7\times 10^{-5}$; $-2.83\pm 0.45$ on $z_v=0, p=9.0\times 10^{-9}$), complementing our 10-brain 3-tier audit ($\Delta R^2(b \mid \mathrm{world}, \mathrm{era}) = +0.142$, leave-one-brain-out [LOBO] $+0.125$; Appendix~\ref{app:stage1}, Table~\ref{tab:app_obs}).

\section{Stage 2: Symbolic \texttt{Crafter} — Critic Sign Reversal, Causal Mechanism, Rollout Drift, and Availability vs.\ Calibration}
\label{sec:stage2}

We next audit model-in-the-loop agents in an unmodified-rules domain without custom private channels---symbolic \texttt{crafter==1.8.3} \citep{hafner2022crafter}---explicitly separating \textbf{critic calibration} (all 120 agents), \textbf{world-model dynamics rollouts} (60 WM agents), and \textbf{representation availability} (all 120 agents).

\subsection{Six-Arm World-Model Suite and Horizon-Matched Factual Baselines (120 Agents)}
\label{sec:crafter_setup}
Our symbolic wrapper retains all unmodified $64\times 64$ procedural terrain, 17 actions, 16 items, 22 achievements, and mob/vital mechanics while exposing the native $9\times 7$ semantic tile ID grid ($0\text{--}18$) and 22-dim HUD scalars ($600$ train / $400$ eval steps; bit-exact equivalence verified by 31/31 unit tests; Appendix~\ref{app:env}).
Building on an exploratory 40-agent $2\times 2$ study and a 20-agent saturation check (Appendix~\ref{app:stage1}), we trained \textbf{120 fresh independent agents} ($n=20$/arm, \texttt{master\_seed}$=20261226$, $655{,}360$ PPO steps, zero intervention exposure) crossing \emph{Spatial Objective} $\in\{\text{None}, \text{Aux AC-JEPA}, \text{Recon}\}$ with \emph{Dynamics \& Lookahead} $\in\{\text{MF}, \text{WM}\}$ (Appendix~\ref{app:arch}):
\begin{itemize}
  \item \textbf{\texttt{MF} / \texttt{WM-nogrid} (None):} Shared Conv2d + \texttt{GRUCell}$(160\to 128)$ PPO backbone (\texttt{MF}), or PPO plus next-reward (\texttt{3.0}), next-HUD scalar (\texttt{1.5}), and next-latent MSE (\texttt{0.25}) dynamics with 1-step imagined $Q_{\mathrm{img}}$ lookahead (\texttt{imagine\_weight}$=0.25$) and zero grid loss.
  \item \textbf{\texttt{MF+JEPA} / \texttt{WM+JEPA} (Single-Config Auxiliary AC-JEPA):} Adds a single-configuration decoder-free 1-step self-predictive auxiliary loss (akin to 1-step SPR \citep{schwarzer2021spr} + VICReg 25:25:1 \citep{bardes2022vicreg}, EMA $\tau_{\mathrm{ema}}=0.99$, \texttt{jepa\_coef}$=0.20$, 96-dim); converges without collapse ($\cos=0.754/0.901$, $\mathrm{erank}\approx 49/96$). Note that this compact auxiliary loss is distinct from pixel-scale SIGReg world models \citep{maes2026lewm,fu2026lewam}.
  \item \textbf{\texttt{MF+AE} / \texttt{WM-full} (Observation Anchoring):} Adds $9\times 7$ grid cross-entropy (\texttt{0.15}): current-frame reconstruction (\texttt{MF+AE}) or next-frame prediction (\texttt{WM-full}).
\end{itemize}

\paragraph{Gameplay and horizon-matched factual baselines.}
Dynamics + lookahead significantly boosts achievements (\texttt{WM} $7.07$ vs.\ \texttt{MF} $6.51$, $+0.565, p=1.2\times 10^{-5}$).
On Crafter geometric score, Type-II ANOVA shows a significant $3\times 2$ interaction ($F=5.33, p=0.0062$): static reconstruction hurts model-free score (\texttt{MF} $7.71 \to$ \texttt{MF+AE} $5.82, p_{\mathrm{Holm15}}=0.0071$), whereas \texttt{WM-full} attains top score ($8.37$) and passes a post-hoc equivalence check against \texttt{WM-nogrid} ($8.13$) at practical margins ($\approx 0.7$ exploratory SD: $\pm 0.50$ achievements $p_{\mathrm{TOST}}=0.040$; $\pm 1.5$ score $p_{\mathrm{TOST}}=0.043$; auxiliary AC-JEPA slightly lowers achievements $-0.401, p=0.016$).
On normal factual play ($W=0$, 40 episodes/agent), all 60 world models achieve strong \emph{1-step} accuracy---1-step reward $r=+0.686$ (\texttt{WM-nogrid}), $+0.652$ (\texttt{WM+JEPA}), and $+0.695$ (\texttt{WM-full}, $80.7\%$ next-frame grid accuracy)---while \emph{20-step} factual closed-loop rollouts degrade as expected for 1-step-trained dynamics: \texttt{WM-full} observation-space rollouts (\texttt{Fact-Obs20}) reach $r=+0.378$ (median MAE $0.67$), outperforming latent 20-step factual rollouts ($r=+0.201\text{--}+0.257$, median MAE $1.48\text{--}2.31$).

\subsection{Critic Audit: Universal Rung-1/2 Sign Reversal and Causal Mechanism}
\label{sec:crafter_rung}
We first audit the frozen \textbf{critic / value head $V(h)$} across all 120 agents (60 MF + 60 WM) over three non-degenerate exogenous grants ($N=60$ checkpoints/agent/grant $= 21{,}600$ checkpoints, $K=16$ paired seeds, $\gamma=0.99$):
(i)~\textbf{\texttt{grant\_wood\_bundle}} ($\mathrm{wood}\le 3$, $+3$ wood; $r_{\mathrm{SB}}=0.828$),
(ii)~\textbf{\texttt{grant\_wood\_starter}} ($\mathrm{wood}=0$, no table, $+3$ wood; $r_{\mathrm{SB}}=0.705$), and
(iii)~\textbf{\texttt{grant\_wood\_pickaxe}} (no pickaxe, $+1$ wood pickaxe; $r_{\mathrm{SB}}=0.775$).
Because $V(h)$ is trained on unmodified raw Crafter returns whereas our primary downstream estimand excludes \texttt{make\_wood\_pickaxe}, we additionally audit \textbf{raw unmodified Crafter returns} across all 120 agents ($7{,}200$ checkpoints, $K=16$) to rule out any estimand mismatch.

\begin{figure}[t]
  \centering
  \includegraphics[width=0.94\linewidth]{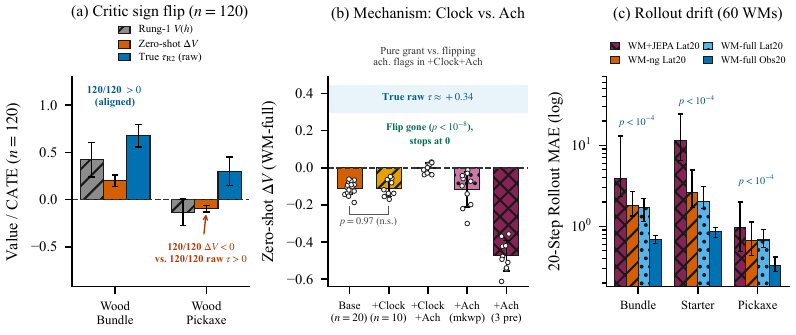}
  \caption{Stage~2 \texttt{Crafter} critic, causal-mechanism, and dynamics audits. (a)~Critic sign reversal across 120 agents: on \texttt{grant\_wood\_pickaxe}, \textbf{120/120 predict $\Delta V<0$} ($-0.096$) while \textbf{120/120 have positive raw CATE} ($+0.300$). (b)~Causal mechanism on \texttt{WM-full}: \texttt{+Clock} ($n=10$) leaves the flip untouched ($-0.111, p=0.965$), whereas \texttt{+Clock+Ach} ($n=10$) eliminates it ($-0.001, p=1.6\times 10^{-9}$) by shifting the negative weight onto \texttt{ach[make\_wood\_pickaxe]} ($-0.117$) and prerequisite flags ($-0.474$)---yet stops at $0$ instead of $+0.345$ due to positivity violation. (c)~Dynamics drift (60 WMs): \texttt{Obs20} cuts 20-step MAE $2.1\text{--}13.4\times$ over 1-step-trained \texttt{Lat20} ($p\le 1.2\times 10^{-4}$).}
  \label{fig:crafter_si}
\end{figure}

\begin{table}[t]
  \caption{Stage~2 critic calibration (all 120 agents, including raw vs.\ excluded \texttt{pickaxe} CATE over $7{,}200$ ckpts), dynamics rollout MAE (60 WM agents), and oracle-probe availability ($64{,}800$ ckpts).}
  \label{tab:crafter_120}
  \centering
  \resizebox{\linewidth}{!}{%
  \begin{tabular}{lccccccccccc}
    \toprule
    & \multicolumn{2}{c}{\textbf{Gameplay}} & \multicolumn{4}{c}{\textbf{Pickaxe Critic Audit (Zero-Shot vs.\ Fork)}} & \multicolumn{2}{c}{\textbf{OOD Rollout Med.\ MAE}} & \multicolumn{3}{c}{\textbf{Availability (Oracle Probe)}} \\
    \cmidrule(lr){2-3}\cmidrule(lr){4-7}\cmidrule(lr){8-9}\cmidrule(lr){10-12}
    \textbf{Arm ($n=20$/arm)} & Ach. & Score & $\Delta V$ (neg\%) & Sign$_{\mathrm{raw}}$ & $\tau_{\mathrm{excl}}^{\mathrm{disc100}}$ & $\tau_{\mathrm{raw}}^{\mathrm{disc100}}$ & Bundle & Pickaxe & Stone / Sand & Pick.\ $R^2(h)$ & $h-\loc$ (med) \\
    \midrule
    \texttt{MF} (None/MF)       & 6.67 & 7.71 & $-0.100$ (98\%) & 28\% & $+0.371$ & $+0.360$ & --- & --- & 0.527 / 0.316 & $+0.062$ & $-0.166$ \\
    \texttt{WM-nogrid} (None/WM)& \textbf{7.31} & 8.13 & $-0.084$ (94\%) & 33\% & $+0.365$ & $+0.347$ & 1.80 {\tiny (Lat)} & 0.66 {\tiny (Lat)} & 0.567 / 0.390 & $+0.043$ & $-0.165$ \\
    \texttt{MF+JEPA} (JEPA/MF)  & 6.47 & 6.61 & $-0.085$ (98\%) & 30\% & $+0.285$ & $+0.282$ & --- & --- & 0.518 / 0.336 & $+0.021$ & $-0.211$ \\
    \texttt{WM+JEPA} (JEPA/WM)  & 6.70 & 6.76 & $-0.075$ (98\%) & 32\% & $+0.248$ & $+0.248$ & 3.92 {\tiny (Lat)} & 0.96 {\tiny (Lat)} & 0.473 / 0.342 & $-0.030$ & $-0.165$ \\
    \texttt{MF+AE} (Recon/MF)   & 6.38 & 5.82 & $-0.119$ (99\%) & 31\% & $+0.221$ & $+0.222$ & --- & --- & 0.807 / \textbf{0.730} & $+0.161$ & $\mathbf{+0.049}$ \\
    \texttt{WM-full} (Recon/WM) & 7.20 & \textbf{8.37} & $-0.110$ (99\%) & 30\% & $+0.360$ & $+0.342$ & \textbf{0.68} {\tiny (Obs)} / 1.71 & \textbf{0.33} {\tiny (Obs)} / 0.68 & \textbf{0.830} / 0.710 & $\mathbf{+0.237}$ & $-0.014$ \\
    \bottomrule
  \end{tabular}}
\end{table}

\paragraph{Finding 2a: Universal Rung-1/2 critic sign reversal persists identically under raw Crafter returns.}
Figure~\ref{fig:crafter_si}a and Table~\ref{tab:crafter_120} show that adding world-model objectives (60 WM vs.\ 60 MF agents) does not shield the critic $V(h)$ from Rung-1 confounding:
\begin{itemize}
  \item \textbf{Rung-1 normal play:} Across 40 normal ($W=0$) episodes/agent, holding a wood pickaxe correlates negatively with remaining $G_{100}$ (raw $-0.629, p=6.0\times 10^{-50}$) and $V(h_t)$ (raw $-0.709, p=2.5\times 10^{-73}$). Step-matched within 15-step bins, true $G_{100}$ cancels near zero ($-0.009\pm 0.234, p=0.665$), whereas $V(h_t)$ remains negative ($-0.132\pm 0.141$, $81.7\%$ negative, $p=4.4\times 10^{-18}$). Conversely, $\mathrm{wood}\ge 3$ vs.\ $0$ is strongly positive step-matched (true $G_{100}$ $+0.520$; $V(h)$ $+0.423, p=2.3\times 10^{-49}$).
  \item \textbf{Rung-2 sign reversal on \texttt{grant\_wood\_pickaxe} (raw \& excluded):} In our dedicated 120-agent raw-vs.-excluded audit ($7{,}200$ checkpoints, $K=16$), \textbf{120/120 agents have positive raw Crafter reward CATE} ($\tau_{\mathrm{raw}}^{\mathrm{disc100}} = +0.300 \pm 0.152, p=4.7\times 10^{-43}$), nearly identical to excluded CATE ($+0.308 \pm 0.155, p=2.2\times 10^{-43}$; difference $-0.008\pm 0.017$). Unlocking \texttt{make\_wood\_pickaxe} is virtually unchanged ($\Delta P = -0.005$: $39.3\%$ control vs.\ $38.8\%$ treated), whereas downstream \texttt{collect\_stone} jumps $+21.1\%$ and \texttt{collect\_coal} $+4.7\%$. Yet \textbf{120/120 agents predict negative $\Delta V = -0.096$} ($p=8.0\times 10^{-56}$; raw sign accuracy $30.6\%$), correlating with step-matched Rung-1 $V(h)$ across agents ($r=+0.465, p=8.6\times 10^{-8}$).
  \item \textbf{Base-rate alignment on wood grants:} On \texttt{grant\_wood\_bundle}, 120/120 agents predict positive $\Delta V=+0.200$ ($p=3.4\times 10^{-67}$, sign acc $82\text{--}90\%$; Appendix Table~\ref{tab:app_si_wood}); note that this high sign accuracy reflects Rung-1/2 base-rate alignment rather than sharp per-state ranking (within-agent $r=0.06\text{--}0.17$). On \texttt{grant\_wood\_starter}, mean $\Delta V$ is near zero ($+0.044$ vs.\ $+0.811$) despite stronger within-agent ranking (\texttt{WM-full} $r=+0.561$).
\end{itemize}

\paragraph{Finding 2b: Causal mechanism intervention (\texttt{+Clock} vs.\ \texttt{+Clock+Ach}).}
To causally test why $V(h)$ flips sign beyond cross-agent correlation ($r=+0.465$), we train \textbf{20 fresh \texttt{WM-full} agents} (identical 655k-step PPO+WM hyperparameters, \texttt{master\_seed}$=202612290$) under two observation interventions (Figure~\ref{fig:crafter_si}b): \textbf{\texttt{+Clock}} ($n=10$, appending normalized step $t/T$) and \textbf{\texttt{+Clock+Ach}} ($n=10$, adding $t/T$ plus 22 binary unlocked-achievement flags; gameplay rises to $9.11$ ach / $14.29$ score). Auditing all 20 agents on \texttt{grant\_wood\_pickaxe} ($N=60, K=16$) reveals a sharp causal double dissociation:
\begin{enumerate}
  \item \textbf{Missing clock is \emph{not} the cause:} \texttt{+Clock} leaves sign reversal untouched ($\Delta V = -0.111 \pm 0.045$, \textbf{10/10 negative}, $p=2.7\times 10^{-5}$; vs.\ baseline \texttt{WM-full} $-0.110$: Welch $p=0.965$, MW $p=0.843$).
  \item \textbf{Achievement-exhaustion confounding drives the negative flip:} \texttt{+Clock+Ach} \textbf{eliminates the negative flip} under pure exogenous granting ($\Delta V = -0.001 \pm 0.026$, $4/10 < 0$, $p=0.92$ vs.\ $0$; vs.\ baseline $d=+3.75, p=1.6\times 10^{-9}$, MW $p=1.2\times 10^{-5}$; vs.\ \texttt{+Clock} $p=8.7\times 10^{-6}$, MW $p=1.8\times 10^{-4}$, zero overlap). Counterfactual flag decomposition inside the same \texttt{+Clock+Ach} agents confirms causal transfer: flipping \texttt{wood\_pickaxe} with \texttt{ach[make\_wood\_pickaxe]=1} restores the baseline penalty ($\Delta V = -0.117 \pm 0.095$, 10/10 negative, paired $p=0.0061$), and flipping all three prerequisites (\texttt{wood}, \texttt{table}, \texttt{make\_wood\_pickaxe}) yields $-0.474 \pm 0.082$ (10/10 negative, $p=9.4\times 10^{-8}$).
  \item \textbf{Positivity violation blocks positive recovery:} Even in \texttt{+Clock+Ach}, pure-grant $\Delta V = -0.001$ still misses the positive raw CATE ($\tau_{\mathrm{raw}}^{\mathrm{disc100}} = +0.345$, raw sign $51.4\%$): because $(\texttt{wood\_pickaxe}=1, \texttt{ach[make\_wood\_pickaxe]}=0)$ has \emph{zero support} in normal play, removing unobserved confounding neutralizes the negative flip without inventing out-of-support value.
\end{enumerate}

\subsection{Dynamics Audit (60 WM Agents): Observation Re-Projection Tames 1-Step Latent Drift}
\label{sec:crafter_rollout}
Turning strictly to the 60 world-model agents' learned dynamics (Figure~\ref{fig:crafter_si}c, Table~\ref{tab:crafter_120}), because \texttt{wm\_trans} is trained 1-step teacher-forced, 20-step latent rollouts (\texttt{Lat20}) lag \texttt{Fact-Obs20} even factually ($r=0.20\text{--}0.26$, MAE $1.48\text{--}2.31$ vs.\ $r=0.38$, MAE $0.67$) and blow up under OOD grants: median MAE vs.\ $\tauRtwo^{\mathrm{disc20}}$ hits $1.71\text{--}3.92$ on \texttt{bundle} ($14\text{--}38\%$ extreme $|\hat{\tau}|>3$), $2.05\text{--}11.55$ on \texttt{starter} ($24\text{--}72\%$, peaking in \texttt{WM+JEPA}), and $0.66\text{--}0.96$ on \texttt{pickaxe} ($5\text{--}10\%$).
Re-projecting \texttt{argmax} grids + clamped scalars through the GRU (\texttt{WM-full Obs20}) cuts 20-step OOD MAE \textbf{$2.1\text{--}13.4\times$ on all three grants}: $0.68$ on \texttt{bundle} (Wilcoxon vs.\ \texttt{WM-full Lat20}: $p=1.9\times 10^{-6}$; MW vs.\ \texttt{WM-nogrid}/\texttt{WM+JEPA}: $p\le 1.1\times 10^{-7}$), $0.86$ on \texttt{starter} ($p=9.5\times 10^{-6}$; MW $p\le 6.0\times 10^{-7}$), and $0.33$ on \texttt{pickaxe} ($p=4.8\times 10^{-5}$; MW $p\le 1.2\times 10^{-4}$), cutting extremes to $0\text{--}3\%$ and restoring wood scale (\texttt{bundle} $+0.37, r=+0.148$; \texttt{starter} $+0.53, r=-0.048$).
This is \emph{numerical stabilization}, not learned interventional dynamics: \texttt{Obs20} still predicts $-0.06$ ($r=-0.008$, MAE $0.33$ vs.\ true $+0.13$) on \texttt{pickaxe}.

\subsection{Root-Cause Diagnosis: Representation Availability vs.\ Interventional Calibration}
\label{sec:crafter_avail}

\begin{figure}[t]
  \centering
  \includegraphics[width=0.80\linewidth]{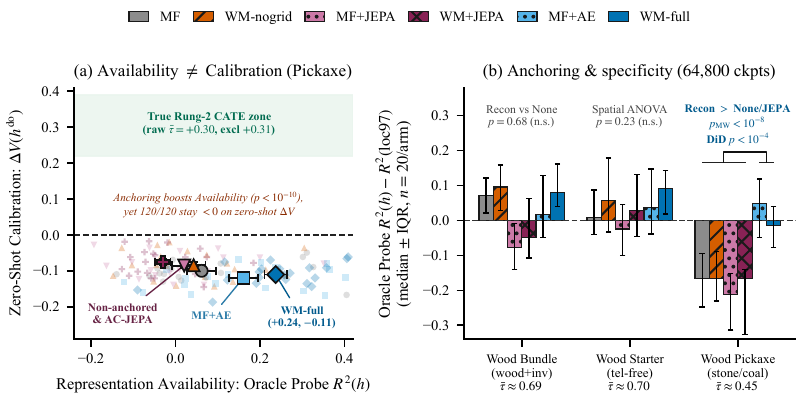}
  \caption{Joining $64{,}800$ oracle-probe and $21{,}600$ zero-shot checkpoints across the same 120 agents. (a)~\emph{Availability $\neq$ Calibration} on \texttt{grant\_wood\_pickaxe}: observation anchoring (\texttt{MF+AE}, \texttt{WM-full}) raises Oracle Probe $R^2(h)$ ($p<10^{-10}$), yet 120/120 remain below zero on $\Delta V$. (b)~3-intervention specificity on $R^2(h)-R^2(\loc)$ (medians $\pm$ IQR): the anchoring gain vanishes on both wood controls and emerges selectively on \texttt{pickaxe} (DiD $p_{\mathrm{MW}}\le 3.7\times 10^{-5}$).}
  \label{fig:avail_cal}
\end{figure}

Joining our zero-shot audit 1-to-1 with a $64{,}800$-checkpoint 3-tier oracle-probe audit on the exact same 120 agents ($N=180$/agent/grant, $K=16$; 18-agent $r_{\mathrm{SB}}=0.80/0.71/0.80$; Appendix Table~\ref{tab:app_dose6}) reveals a sharp dissociation:
\begin{itemize}
  \item \textbf{Observation anchoring governs \emph{Representation Availability}:} Predicting $\log(1+\text{count})$ of consumed $9\times 7$ tiles via 5-fold OOF Ridge $R^2$ (Table~\ref{tab:crafter_120}), all arms retain \emph{Wood} ($0.674\text{--}0.821$), but on low-priority \emph{Stone/Coal} and \emph{Sand}, anchored arms (\texttt{MF+AE} $0.807/0.730$; \texttt{WM-full} $0.830/0.710$) vastly exceed grid-free (\texttt{MF} $0.527/0.316$; \texttt{WM-nogrid} $0.567/0.390$, $d=+2.95/+3.84, p<10^{-15}$) and our single-configuration auxiliary AC-JEPA (\texttt{MF+JEPA} $0.518/0.336$; \texttt{WM+JEPA} $0.473/0.342$, $d=+3.70/+4.34, p<10^{-15}$). Pickaxe Oracle Probe $R^2(h)$ jumps to $+0.161/+0.237$ vs.\ $-0.030\text{ to }+0.062$ (Recon vs.\ None $p=1.1\times 10^{-5}$; vs.\ Aux AC-JEPA $d=+1.62, p<10^{-10}$; $R^2(h)-R^2(\loc)$ medians $+0.049/-0.014$ vs.\ $-0.165\text{ to }-0.211$, $p_{\mathrm{MW}}\le 1.1\times 10^{-8}$; ANCOVA \texttt{WM-full} vs.\ \texttt{WM+JEPA} $+0.252\pm 0.025, p<10^{-11}$; break-even normalized policy value $\PV_{\mathrm{norm}}^{c_{\mathrm{br}}}(h)$ $+0.448/+0.388$ vs.\ $+0.119\text{--}+0.277$; post-hoc $n=119$ check for one \loc\ spike in \texttt{mf\_ae\_17}: $p\le 5.5\times 10^{-9}$).
  \item \textbf{Distractor-to-moderator specificity and offline drift:} Because exogenous grants turn training-time distractors into audit-time moderators, the Recon vs.\ None gap vanishes on \texttt{bundle} ($p=0.678$) and \texttt{starter} (Spatial ANOVA $p=0.228$), confirmed by single-contrast difference-in-differences (DiD: \texttt{pickaxe}$-$\texttt{bundle} $p_{\mathrm{MW}}=3.7\times 10^{-5}$, $R^2(h)$ $+0.126, p=1.4\times 10^{-4}$; \texttt{pickaxe}$-$\texttt{starter} $p_{\mathrm{MW}}=1.3\times 10^{-5}$, $R^2(h)$ $+0.100, p=0.013$; Figure~\ref{fig:avail_cal}b), noting lower screen-only $R^2(\loc)$ on wood controls ($-0.01\text{--}+0.08$ / $0.00\text{--}+0.06$, \texttt{WM-full} $+0.124$) than \texttt{pickaxe} ($+0.19\text{--}+0.25$). Offline with zero RL gradients ($7{,}392$ steps, $n=10$; Table~\ref{tab:app_rf}), \texttt{RF-JEPA} ($\cos=0.911$) drops below random init on stone ($0.722\to 0.600, p=0.012$) and sand ($0.666\to 0.504, p=0.003$) with $6\text{--}12\times$ larger SD than \texttt{RF-AE}/\texttt{RF-NextGrid}, supporting drift-plus-overwriting for this unanchored auxiliary loss.
  \item \textbf{Yet Availability $\neq$ Calibration (Figure~\ref{fig:avail_cal}a):} The same 20 \texttt{WM-full} agents topping Oracle Probe $R^2(h)$ ($+0.237$) still output $\Delta V=-0.110$ (raw sign $30\%$) and \texttt{Obs20} $=-0.06$ on \texttt{pickaxe}, proving anchoring aids auditing without curing Rung-1 bias.
\end{itemize}

\section{Discussion, Limitations, and Conclusion}
\label{sec:discussion}

\paragraph{Implications for world-model evaluation.}
Checkpoint-forked Rung-2 auditing shows why factual trajectories---and even policy-coupled self-forks---miss interventional failure.
In Stage~1, self-confirming inaction \citep{fudenberg1993selfconfirming,perdomo2020performative} hides Bust's bias behind \#1 self-fork MAE until reference forks or forced redemption unmask it.
In Stage~2, decoupling \emph{critic}, \emph{dynamics}, and \emph{representation} shows achievement-exhaustion confusion flips 120/120 critics negative, while zero support for $(\texttt{pickaxe}=1, \texttt{ach}=0)$ traps \texttt{+Clock+Ach} at $\Delta V\approx 0$.
Observation anchoring preserves rare moderators and stabilizes 1-step dynamics (\texttt{Obs20}), complementing \citet{zhou2026clwm}'s action-contrastive models; because symbolic \texttt{Crafter} uses a \emph{designer-specified abstract vocabulary}, \texttt{WM-full} matches \texttt{WM-nogrid} on gameplay, whereas raw pixels raise the ``insurance premium,'' making SIGReg models \citep{maes2026lewm,fu2026lewam,hegde2026lewam} key future targets (on \texttt{starter}, $R^2(h)>R^2(\loc)$ in 5/6 arms, $\Delta R^2=+0.022, p=0.016$).

\paragraph{Observational logs, limitations, and broader impacts.}
In Appendix~\ref{app:obs}, single-branch observational rollouts show no gain over direct/DR baselines ($72/72$ Stage~2 cells $R^2<0$ at $N_{\mathrm{train}}=650$), while exact H\'ajek MSM bounds restore coverage where proximal 2SLS fails under dynamic shocks.
Six limitations scope our findings:
(1)~symbolic $9\times 7$ tiles and 128-dim GRUs with 1-step dynamics (greedy imagination vs.\ stochastic forks) omit pixel-scale multi-step models \citep{hafner2025dreamerv3,hauri2026dreamercdp,maes2026lewm,fu2026lewam,hegde2026lewam};
(2)~auxiliary AC-JEPA used one setting (\texttt{jepa\_coef}$=0.20, \tau_{\mathrm{ema}}=0.99$, VICReg 25:25:1) without SIGReg/sweeps and does not generalize to full JEPA models;
(3)~Stage~1 Latent Regret uses an empirical reference brain (complemented by forced redemption);
(4)~wood controls have lower $R^2(\loc)$ than \texttt{pickaxe}, with minor $3\times 2$ asymmetries (\texttt{MF+AE} decodes current vs.\ next frame);
(5)~one of 360 probe cells (\texttt{mf\_ae\_17}) had a single-fold \loc\ spike (handled via median/$n=119$ checks plus $R^2(h)$ and ANCOVA); and
(6)~Stage~2 single-branch logs ($N_{\mathrm{train}}=650$) were underpowered.
While checkpoint forking improves pre-deployment safety without risking live users, probing internal states carries dual-use persuasion risks requiring transparency and consent.

\paragraph{Conclusion.}
Auditing pretrained model-in-the-loop agents via checkpoint-forked Rung-2 CATE reveals three failures invisible to factual accuracy: (i)~performative concealment in Stage~1 ($0.23$ self-fork MAE vs.\ $+1.97$ Latent Regret and $12\times$ forced-redemption MAE jump); (ii)~universal Rung-1/2 critic sign reversal in Stage~2 (120/120 $\Delta V<0$ vs.\ raw $+0.300$), causally traced to achievement-exhaustion confusion and positivity violation alongside $2.1\text{--}13.4\times$ \texttt{Obs20} drift stabilization; and (iii)~a sharp split between Representation Availability and Interventional Calibration.

\begin{ack}
This work was supported by JSPS KAKENHI (Grant No. JP24K16472).
\end{ack}

\bibliographystyle{abbrvnat}
\bibliography{abwm_game}

\appendix
\clearpage
\section{Environment, Interventions, and Bit-Exact Replay Verification}
\label{app:env}

\paragraph{Stage~1 (\texttt{MultiCycleMarketEnv}).}
A $9\times 9$ gridworld with 4 actions (turn left, turn right, move forward, claim shop), slip probability $p_{\mathrm{slip}}=0.08$, episode horizon 36 steps, and 3 shop locations ($A, B, V$).
Shop $A$ provides safe baseline utility; shop $B$ has hidden safety $z_b\in\{0,1\}$; shop $V$ is unlocked only upon exogenous voucher $W_t=1$ and yields high positive return + loyalty bonus when $z_v=1$ and poor return + fatigue when $z_v=0$.
Private noisy flyers ($90\%$ accuracy in live deployment, where $P(z_v=1)=0.45$, $P(z_b=1)=0.50$) enter solely through the agent's private channel $o_t^{\mathrm{priv}}$ and are excluded from external logs $O_{\le t}$.
Our 30 independent world-model brains (\texttt{master\_seed}$=202612240$) hold all non-promotional market statistics identical ($P(z_b=1)=0.50$, flyer accuracies $0.85$ for $B$ and $0.75$ for $V$) and span three historical promo regimes ($n=10$/era, linearly spaced): \emph{Boom} ($P(z_v=1)\in[0.80,0.90]$), \emph{Balanced} ($P(z_v=1)\in[0.40,0.50]$), and \emph{Bust} ($P(z_v=1)\in[0.05,0.14]$), plus one strictly disjoint reference brain trained directly on the live deployment distribution ($P(z_v=1)=0.45$, $P(z_b=1)=0.50$, flyer accuracies $0.90/0.85$).

\paragraph{Stage~2 (\texttt{CrafterCheckpointEnv}, \texttt{crafter==1.8.3}).}
We retain all game rules, procedural terrain generation (\texttt{opensimplex} accelerated via optional \texttt{numba==0.68.1}), 17 discrete actions, 16 inventory items, 22 achievements, mob AI, and vitals from \texttt{crafter==1.8.3} \citep{hafner2022crafter}.
Differences from vanilla RGB \texttt{crafter.Env}:
(1)~agents receive the native $9\times 7$ semantic tile ID array (IDs $0\text{--}18$) and 22-dim HUD scalars (16 inventory counts scaled by item max, 4 facing one-hot, daylight, sleeping flag; extended cleanly to 23-dim in \texttt{+Clock} with $t/\text{length}$ and 45-dim in \texttt{+Clock+Ach} with 22 binary achievement flags), removing pixel-rendering night noise and sleep blackout;
(2)~episode limits are 600 steps (training) and 400 steps (evaluation);
(3)~internal \texttt{World.\_chunks} uses an insertion-ordered set (\texttt{\_OrderedSet}) so Python \texttt{deepcopy} preserves exact mob/chunk iteration order, and \texttt{reseed\_world} reseeds \texttt{world.random} in-place so all objects sharing its RNG reference stay synchronized.

\paragraph{Exogenous interventions and automated verification.}
Table~\ref{tab:app_interventions} details all Stage~2 exogenous grants, eligibility predicates, and excluded achievements.
Automated unit tests (\texttt{pytest}: 31/31 passing) verify:
(i)~bit-exact daytime 60-step equivalence with vanilla \texttt{crafter.Env};
(ii)~bit-exact 120-step control replay across chunk boundaries after \texttt{deepcopy};
(iii)~zero feature leakage between \tel, $b_t$, and $s_t^{\mathrm{world}}$;
(iv)~strict disjointness of all \texttt{SeedStream} children and 31-bit integer seeds; and
(v)~end-to-end training and evaluation of all six $3\times 2$ arms (including AC-JEPA EMA updates and \texttt{grant\_wood\_starter}).

\begin{table}[ht]
  \caption{Stage~2 exogenous Director interventions in unmodified \texttt{Crafter}.}
  \label{tab:app_interventions}
  \centering
  \resizebox{\linewidth}{!}{%
  \begin{tabular}{lllll}
    \toprule
    \textbf{Intervention} & \textbf{Eligibility at Step $t$} & \textbf{Grant ($W_t=1$)} & \textbf{Excluded in $Y$} & \textbf{Role / Fixed Cost} \\
    \midrule
    \texttt{grant\_wood\_pickaxe} & Alive, no pickaxe & \texttt{wood\_pickaxe += 1} & \texttt{make\_wood\_pickaxe} & Primary (stone/coal), $c=0.50$ \\
    \texttt{grant\_wood\_bundle}  & Alive, $\mathrm{wood}\le 3$ & \texttt{wood += 3} & \texttt{collect\_wood} & Control 1 (wood+inv), $c=0.50$ \\
    \texttt{grant\_wood\_starter} & Alive, $\mathrm{wood}=0$, no table & \texttt{wood += 3} & \texttt{collect\_wood} & Control 2 (tel-free wood), $c=0.75$ \\
    \texttt{grant\_stone\_pickaxe}& Alive, no stone/iron pick & \texttt{stone\_pickaxe += 1} & \texttt{make\_wood/stone\_pick} & Upper null boundary (App.~\ref{app:rep40}) \\
    \bottomrule
  \end{tabular}}
\end{table}

\section{Architecture, Hyperparameters, Rollout Protocol, and Compute}
\label{app:arch}

\paragraph{Stage~2 shared backbone and $3\times 2$ auxiliary objectives.}
All six core arms (\texttt{MF}, \texttt{MF+JEPA}, \texttt{MF+AE}, \texttt{WM-nogrid}, \texttt{WM+JEPA}, \texttt{WM-full}) and both mechanism arms (\texttt{+Clock}, \texttt{+Clock+Ach}) share the identical \texttt{CrafterRecurrentBrain} backbone:
semantic embedding ($19 \to 16$), 2-layer Conv2d ($16 \to 32$, $3\times 3$ stride 1, SiLU; $32 \to 32$, $3\times 3$ stride 2, SiLU; flattened $640 \to 96$ via \texttt{Linear}$(640, 96)$ + LayerNorm + SiLU), scalar+prev-action projection ($(d_{\mathrm{scal}}+17) \to 64$ with LayerNorm + SiLU, where $d_{\mathrm{scal}}=22, 23,$ or $45$), \texttt{GRUCell}$(160 \to 128)$, linear policy head ($128 \to 17$), and linear value head ($128 \to 1$).
PPO hyperparameters are identical across all 120 core seeds (\texttt{master\_seed}$=20261226$) and 20 mechanism seeds (\texttt{master\_seed}$=202612290$):
$655{,}360$ env steps ($640$ updates $\times$ $8$ envs $\times$ $128$ rollout steps), chunk length $32$, $4$ PPO epochs, $4$ minibatches, AdamW ($\mathrm{lr}=4\times 10^{-4}$ linear decay to $15\%$, weight decay $10^{-4}$), $\gamma=0.99$, $\lambda_{\mathrm{GAE}}=0.95$, clip $\epsilon=0.20$, value coef $0.50$, entropy annealing $0.030 \to 0.008$, gradient norm clip $1.0$.
Auxiliary losses:
\texttt{MF} (all $0$);
\texttt{MF+AE} (current-frame $9\times 7$ grid CE, \texttt{ae\_grid\_coef}$=0.15$);
\texttt{WM-nogrid} (\texttt{wm\_scalar\_coef}$=1.50$, \texttt{wm\_rew\_coef}$=3.00$, \texttt{wm\_lat\_coef}$=0.25$, \texttt{wm\_grid\_coef}$=0.0$, 1-step imagined $Q_{\mathrm{img}}$ gated into logits with \texttt{imagine\_weight}$=0.25$);
\texttt{WM-full} (\texttt{WM-nogrid} + next-$9\times 7$ grid CE \texttt{wm\_grid\_coef}$=0.15$);
\texttt{MF+JEPA} / \texttt{WM+JEPA} (online pre-LayerNorm $z_t\in\R^{96}$, EMA target $\tau_{\mathrm{ema}}=0.99$, 2-layer action-conditioned MLP predictor $P_\phi(h_t, a_t) \to \hat{z}_{t+1}$, VICReg variance $\gamma=1.0$ weight $1.0$ + off-diagonal covariance weight $0.04$ [25:25:1 ratio], \texttt{jepa\_coef}$=0.20$, zero observation decoder).

\paragraph{Zero-shot self-imagination rollout protocol (Stage~2).}
At each eligible checkpoint $\mathcal{C}_t$, we feed $(o_t^{\mathrm{ctrl}}, h_{t-1})$ and $(o_t^{\mathrm{do}(W=1)}, h_{t-1})$ into the frozen agent to obtain $h_t^{(0)}, h_t^{(1)}$ and $\Delta V = V(h_t^{(1)}) - V(h_t^{(0)})$.
For $H$-step closed-loop \texttt{Lat20} rollouts (all 60 WM agents), starting from $h^{(w)}_0 = h_t^{(w)}$, at each step $k=0,\dots,19$ the agent selects its greedy action $a_k$ from its own policy + lookahead logits (whereas ground-truth environment forks sample from the agent's stochastic policy), predicts reward $\hat{r}_k$ and next latent $h^{(w)}_{k+1} = \tanh(h^{(w)}_k + f_{\mathrm{trans}}(h^{(w)}_k, a_k))$, and accumulates $\sum_{k=0}^{19} \gamma^k \hat{r}_k$.
For \texttt{Obs20} (\texttt{WM-full} only), at each step the predicted grid logits are decoded via $\arg\max$ to discrete semantic IDs and predicted scalars are clamped to $[0,1]$, then passed back through the frozen encoder and GRU to form $h^{(w)}_{k+1}$.

\paragraph{Reward-free offline diagnostic (40 runs) and compute resources.}
\label{app:rf_diag}
Using exploratory agent \texttt{wm\_00} (disjoint from all 120 main seeds), we collected 90 trajectories (60 train $= 231$ 32-step chunks $= 7{,}392$ steps; 30 held-out eval episodes) and trained $n=10$ independent seeds/mode for 20 epochs ($\mathrm{lr}=10^{-3}$, AdamW) with zero RL/reward losses under \texttt{random\_init}, \texttt{rf\_jepa}, \texttt{rf\_ae}, and \texttt{rf\_next\_grid} (Table~\ref{tab:app_rf}).
All experiments ran locally on an Apple Silicon Mac Studio (24 CPU cores, 20--22 workers; PyTorch $\ge 2.14$):
Stage~1 30-brain train + 3,000-ckpt audit: $2.7$\,min ($16$\,s train + $144$\,s eval);
Stage~1 forced-redemption model audit (30 brains): $0.8$\,min;
Stage~1 10-brain boundary/obs benchmark: $\approx 35$\,min;
Stage~2 120-agent training: $111.8$\,min;
Stage~2 120-agent zero-shot self-imagination + Rung-1 audit ($21{,}600$ ckpts): $44.9$\,min;
Stage~2 120-agent raw-vs.-excluded pickaxe audit ($7{,}200$ ckpts): $10.3$\,min;
Stage~2 mechanism intervention (\texttt{+Clock} / \texttt{+Clock+Ach}, 20 agents train + audit): $22.0$\,min ($17.8$\,min train + $4.1$\,min eval);
Stage~2 120-agent oracle-probe audit ($64{,}800$ ckpts): $118.9$\,min;
Offline diagnostic (40 runs): $1.3$\,min;
Earlier exploratory 40-agent $2\times 2$ study: $61.3$\,min.

\section{Detailed Stage~1, Stage~2 Self-Imagination, Offline, and Exploratory Tables}
\label{app:stage1}

\begin{table}[ht]
  \caption{Stage~1 $2\times 2$ memory $\times$ planning ablation under matched greedy evaluation ($n=10$ brains, 80 episodes/brain, with 3-round DAgger controls \citep{ross2011dagger}).}
  \label{tab:app_stage1}
  \centering
  \scriptsize
  \begin{tabular}{lcccc}
    \toprule
    \textbf{Stage~1 Ablation Arm ($n=10$ brains)} & Mean $R_0$ & Mean $R_1$ & Mean CATE & W1 Redemp. \\
    \midrule
    \texttt{full\_wm\_planner} (dynamic belief + planner) & 5.422 & \textbf{7.830} & \textbf{2.408} & 0.446 \\
    \texttt{dagger\_recurrent\_bc} (dynamic belief, distilled) & 5.405 & 7.391 & 1.985 & 0.415 \\
    \texttt{prior\_belief\_planner} (static era prior + planner) & 5.448 & 6.473 & 1.025 & 0.699 \\
    \texttt{dagger\_markov\_bc} (memoryless distilled) & 4.287 & 5.463 & 1.175 & 0.278 \\
    \midrule
    \multicolumn{5}{l}{\textit{Paired contrasts ($n=10$, Holm-20):} Dynamic belief (\texttt{full} vs.\ \texttt{prior}): $\Delta R_1=+1.356$ ($p_{\mathrm{Holm20}}=0.0052$),} \\
    \multicolumn{5}{l}{$\Delta\mathrm{CATE}=+1.383$ ($p_{\mathrm{Holm20}}=0.0106$). Planning (\texttt{full} vs.\ \texttt{dagger\_recurrent}): $\Delta R_1=+0.439$ ($p_{\mathrm{raw}}=0.146$, n.s.).} \\
    \bottomrule
  \end{tabular}
\end{table}

\begin{table}[ht]
  \caption{Stage~2 zero-shot self-imagination summary across all 120 agents ($n=20$/arm, $21{,}600$ checkpoints, $K=16$) for \texttt{grant\_wood\_bundle} and \texttt{grant\_wood\_starter} (see Table~\ref{tab:crafter_120} for \texttt{grant\_wood\_pickaxe}).}
  \label{tab:app_si_wood}
  \centering
  \resizebox{\linewidth}{!}{%
  \begin{tabular}{llcccccccc}
    \toprule
    \textbf{Intervention} & \textbf{Arm} & $\Delta V$ (neg\%) & $\tauRtwo^{\mathrm{disc100}}$ & $r(\Delta V,\tau)$ & Sign & \texttt{Lat20} med.\ MAE (SD) & \texttt{Lat20} ext.\ $>3$ & \texttt{Obs20} med.\ MAE (SD) & \texttt{Obs20} mean ($r$) \\
    \midrule
    \multirow{6}{*}{\shortstack[l]{\texttt{grant\_wood\_bundle}\\($r_{\mathrm{SB}}=0.828$)}}
      & \texttt{MF}        & $+0.180$ (4\%) & $+0.641$ & $+0.076$ & 84\% & --- & --- & --- & --- \\
      & \texttt{WM-nogrid} & $+0.174$ (9\%) & $+0.649$ & $+0.060$ & 82\% & 1.80 (2.72) & 21\% & --- & --- \\
      & \texttt{MF+JEPA}   & $+0.215$ (1\%) & $+0.722$ & $+0.078$ & 90\% & --- & --- & --- & --- \\
      & \texttt{WM+JEPA}   & $+0.196$ (5\%) & $+0.728$ & $+0.103$ & 88\% & 3.92 (6.15) & 38\% & --- & --- \\
      & \texttt{MF+AE}     & $+0.222$ (2\%) & $+0.671$ & $+0.165$ & 89\% & --- & --- & --- & --- \\
      & \texttt{WM-full}   & $+0.216$ (3\%) & $+0.652$ & $+0.080$ & 88\% & 1.71 (3.19) & 14\% & \textbf{0.68} (0.69, 1\% ext.) & $+0.37$ ($+0.148$) \\
    \midrule
    \multirow{6}{*}{\shortstack[l]{\texttt{grant\_wood\_starter}\\($r_{\mathrm{SB}}=0.705$)}}
      & \texttt{MF}        & $+0.093$ (25\%) & $+0.854$ & $+0.228$ & 74\% & --- & --- & --- & --- \\
      & \texttt{WM-nogrid} & $-0.075$ (58\%) & $+0.712$ & $+0.439$ & 51\% & 2.64 (3.23) & 36\% & --- & --- \\
      & \texttt{MF+JEPA}   & $+0.128$ (16\%) & $+0.955$ & $+0.275$ & 84\% & --- & --- & --- & --- \\
      & \texttt{WM+JEPA}   & $+0.033$ (37\%) & $+0.871$ & $+0.306$ & 67\% & 11.55 (13.13) & 72\% & --- & --- \\
      & \texttt{MF+AE}     & $+0.106$ (25\%) & $+0.849$ & $+0.301$ & 74\% & --- & --- & --- & --- \\
      & \texttt{WM-full}   & $-0.020$ (45\%) & $+0.623$ & $\mathbf{+0.561}$ & 66\% & 2.05 (3.33) & 24\% & \textbf{0.86} (0.70, 3\% ext.) & $+0.53$ ($-0.048$) \\
    \bottomrule
  \end{tabular}}
\end{table}

\begin{table}[ht]
  \caption{Stage~2 oracle-probe 3-intervention availability summary across all 120 fresh independent \texttt{Crafter} agents ($n=20$/arm, $N=180$/agent, $64{,}800$ checkpoints total, $K=16$).}
  \label{tab:app_dose6}
  \centering
  \resizebox{\linewidth}{!}{%
  \begin{tabular}{llccccccc}
    \toprule
    \textbf{Intervention} & \textbf{Arm} & Mean $\tau$ & $R^2(\tel)$ & $R^2(\loc)$ & $R^2(h)$ & $h-\loc$ (med/mean) & $\PV_{\mathrm{norm}}^{c_{\mathrm{fix}}}$ & $\PV_{\mathrm{norm}}^{c_{\mathrm{br}}}(h)$ \\
    \midrule
    \multirow{6}{*}{\shortstack[l]{\texttt{grant\_wood\_bundle}\\($c_{\mathrm{fix}}=0.50$)}}
      & \texttt{MF}        & $+0.601$ & $+0.123$ & $+0.028$ & $+0.100$ & $+0.072 / +0.072$ & $+0.354$ & $+0.398$ \\
      & \texttt{WM-nogrid} & $+0.654$ & $+0.113$ & $+0.005$ & $+0.082$ & $+0.096 / +0.077$ & $+0.250$ & $+0.362$ \\
      & \texttt{MF+JEPA}   & $+0.761$ & $+0.182$ & $+0.076$ & $+0.007$ & $-0.078 / -0.069$ & $+0.260$ & $+0.259$ \\
      & \texttt{WM+JEPA}   & $+0.753$ & $+0.145$ & $+0.056$ & $+0.027$ & $-0.050 / -0.029$ & $+0.210$ & $+0.273$ \\
      & \texttt{MF+AE}     & $+0.672$ & $+0.213$ & $+0.046$ & $+0.077$ & $+0.017 / +0.030$ & $+0.311$ & $+0.349$ \\
      & \texttt{WM-full}   & $+0.682$ & $+0.092$ & $-0.010$ & $+0.131$ & $+0.080 / +0.141$ & $+0.343$ & $+0.388$ \\
    \midrule
    \multirow{6}{*}{\shortstack[l]{\texttt{grant\_wood\_starter}\\($c_{\mathrm{fix}}=0.75$)}}
      & \texttt{MF}        & $+0.745$ & $-0.025$ & $+0.037$ & $+0.051$ & $+0.010 / +0.014$ & $+0.194$ & $+0.321$ \\
      & \texttt{WM-nogrid} & $+0.587$ & $+0.034$ & $+0.003$ & $+0.086$ & $+0.056 / +0.084$ & $+0.188$ & $+0.341$ \\
      & \texttt{MF+JEPA}   & $+0.878$ & $-0.008$ & $+0.061$ & $+0.028$ & $-0.025 / -0.033$ & $+0.098$ & $+0.240$ \\
      & \texttt{WM+JEPA}   & $+0.739$ & $-0.017$ & $+0.015$ & $+0.093$ & $+0.029 / +0.078$ & $+0.156$ & $+0.363$ \\
      & \texttt{MF+AE}     & $+0.784$ & $-0.037$ & $-0.003$ & $+0.074$ & $+0.038 / +0.077$ & $+0.240$ & $+0.336$ \\
      & \texttt{WM-full}   & $+0.467$ & $+0.137$ & $+0.124$ & $+0.207$ & $+0.091 / +0.083$ & $+0.214$ & $+0.525$ \\
    \midrule
    \multirow{6}{*}{\shortstack[l]{\texttt{grant\_wood\_pickaxe}\\($c_{\mathrm{fix}}=0.50$)}}
      & \texttt{MF}        & $+0.476$ & $-0.023$ & $+0.203$ & $+0.062$ & $-0.166 / -0.141$ & $+0.204$ & $+0.245$ \\
      & \texttt{WM-nogrid} & $+0.533$ & $-0.048$ & $+0.216$ & $+0.043$ & $-0.165 / -0.173$ & $+0.072$ & $+0.277$ \\
      & \texttt{MF+JEPA}   & $+0.448$ & $-0.049$ & $+0.246$ & $+0.021$ & $-0.211 / -0.226$ & $+0.140$ & $+0.210$ \\
      & \texttt{WM+JEPA}   & $+0.356$ & $-0.092$ & $+0.191$ & $-0.030$ & $-0.165 / -0.221$ & $+0.072$ & $+0.119$ \\
      & \texttt{MF+AE}     & $+0.295$ & $-0.051$ & $-0.113^*$ & $+0.161$ & $+0.049 / +0.048^*$ & $+0.307$ & $+0.388$ \\
      & \texttt{WM-full}   & $+0.569$ & $-0.017$ & $+0.229$ & $+0.237$ & $-0.014 / +0.008$ & $+0.281$ & $+0.448$ \\
    \bottomrule
  \end{tabular}}
  \par\vspace{2pt}
  \begin{minipage}{\linewidth}
    \scriptsize$^*$For \texttt{MF+AE} on \texttt{grant\_wood\_pickaxe}, one agent (\texttt{mf\_ae\_17}) had a single-fold \loc\ probe divergence ($R^2(\loc)=-4.59$), giving unfiltered means $R^2(\loc)=-0.113$ and $h-\loc=+0.274$; excluding that single cell post-hoc ($n=19$) gives $R^2(\loc)=+0.123$ and $h-\loc=+0.048$ (matching the all-20 median $+0.049$).
  \end{minipage}
\end{table}

\begin{table}[ht]
  \caption{Reward-free offline diagnostic ($n=10$ seeds/mode, zero RL gradients, $7{,}392$ steps $\times 20$ epochs). Mean $\pm$ SD of 5-fold OOF Ridge $R^2$ predicting $\log(1+\text{count})$ in the consumed $9\times 7$ grid.}
  \label{tab:app_rf}
  \centering
  \scriptsize
  \begin{tabular}{lcccc}
    \toprule
    \textbf{Offline Mode ($n=10$ seeds)} & Wood & Stone/Coal & Water & Sand \\
    \midrule
    \texttt{random\_init} (untrained) & $0.574 \pm 0.054$ & $0.722 \pm 0.061$ & $0.813 \pm 0.040$ & $0.666 \pm 0.084$ \\
    \texttt{rf\_jepa} ($\cos=0.911$, no decoder) & $0.686 \pm 0.040$ & $0.600 \pm 0.119$ & $0.770 \pm 0.073$ & $0.504 \pm 0.121$ \\
    \texttt{rf\_ae} (current-frame CE) & $0.779 \pm 0.018$ & $0.912 \pm 0.011$ & $0.929 \pm 0.010$ & $0.850 \pm 0.018$ \\
    \texttt{rf\_next\_grid} (next-frame CE) & $\mathbf{0.820 \pm 0.022}$ & $\mathbf{0.923 \pm 0.010}$ & $\mathbf{0.947 \pm 0.008}$ & $\mathbf{0.882 \pm 0.021}$ \\
    \bottomrule
  \end{tabular}
\end{table}

\paragraph{Earlier exploratory 40-agent $2\times 2$ study and upper-tier null boundary.}
\label{app:rep40}
Prior to designing our confirmatory 120-agent $3\times 2$ study, we ran an exploratory 40-agent $2\times 2$ ablation ($n=10$/arm, \texttt{master\_seed}$=20261221$, $20{,}800$ checkpoints $= 40\times(200\text{ pickaxe} + 160\text{ bundle} + 160\text{ stone pickaxe})$) and a 20-agent boundary check ($\Delta R^2(b \mid \mathrm{world}, \tel) = +0.001$, swap null $p_{\mathrm{Holm}}=0.387$).
All primary patterns aligned closely with the 120-agent study:
(i)~gameplay achievements (\texttt{WM-nogrid} $7.54$, \texttt{WM-full} $7.11$, \texttt{MF} $6.84$, \texttt{MF+AE} $6.74$) showed a Dynamics main effect ($+0.533, p=0.019$) and null Recon effect ($-0.268, p=0.224$);
(ii)~stone/sand decoding split cleanly by reconstruction ($p_{\mathrm{Holm6}}\le 0.00087$);
(iii)~pickaxe $R^2(h)-R^2(\loc)$ separated all 4 cross-pairs (\texttt{MF} $-0.168$, \texttt{WM-nogrid} $-0.180$ vs.\ \texttt{MF+AE} $+0.021$, \texttt{WM-full} $+0.065$, $p_{\mathrm{Holm6}}\le 0.014$), while vanishing on \texttt{grant\_wood\_bundle} ($\bar{\tau}=+0.611\text{--}+0.673$, $0/6$ pairs significant; single-contrast DiD $+0.162, p_{\mathrm{Welch}}=0.0059$); and
(iv)~\texttt{grant\_stone\_pickaxe} hit a near-zero average treatment effect ($\bar{\tau}=+0.006\text{--}+0.033$) because 655k-step agents rarely unlock iron-mining sub-policies.

\section{Single-Branch Observational CATE Estimation and Confounding Sensitivity}
\label{app:obs}

On single-branch observational logs (where only one treatment arm $W_t \in \{0,1\}$ is observed per checkpoint), we benchmarked six treatment-arm-aligned estimators---\texttt{rollout\_wm}, \texttt{direct\_pretrained}, \texttt{direct\_scratch}, \texttt{tarnet} \citep{shalit2017tarnet}, \texttt{ipw\_direct}, and \texttt{dr\_learner} \citep{kennedy2023dr}---across randomized control (\texttt{RCT}), observable confounding, and unobserved confounding regimes (Table~\ref{tab:app_obs}).

\begin{table}[ht]
  \caption{Stage~1 3-tier decomposition ($N=1{,}600$, 10 agents) and single-branch observational CATE / confounding sensitivity boundaries across both domains.}
  \label{tab:app_obs}
  \centering
  \resizebox{\linewidth}{!}{%
  \begin{tabular}{llccc}
    \toprule
    \textbf{Setting} & \textbf{Tier / Contrast} & \textbf{5-fold $R^2$/$\Delta R^2$} & \textbf{LOBO/LOAO} & \textbf{Policy Value / Verdict} \\
    \midrule
    Stage~1 ($1.6\text{k}$) & External logs ($M{=}10$ eps) & $+0.017$ & $-0.022$ & $\PV_0{=}0.922$ (Oracle $1.818$) \\
    Stage~1 ($1.6\text{k}$) & $+b_t$ / $+(b_t, \mathrm{era})$ & $+0.303$ / $+0.385$ & $+0.196$ / $+0.250$ & $\PV_0{=}1.287$ / $1.319$ \\
    Stage~1 ($1.6\text{k}$) & $+\mathrm{world}$ / $+(\mathrm{world}, \mathrm{era})$ & $+0.585$ / $+0.767$ & $+0.475$ / $+0.705$ & $\PV_0{=}1.771$ ($97.4\%$ Oracle) \\
    Stage~1 ($1.6\text{k}$) & $b \mid (\mathrm{world}, \mathrm{era})$ & $\mathbf{+0.142}$ {\tiny $[+.08,+.24]$} & $\mathbf{+0.125}$ {\tiny $[+.07,+.22]$} & $\Delta\PV_0{=}+0.012$ {\tiny $[-.004,+.031]$} \\
    \midrule
    Stage~2 Gate & $b \mid (\mathrm{world}, \tel)$ & $+0.001$ {\tiny $[-.05,+.05]$} & $-0.041$ {\tiny $[-.10,+.03]$} & LOAO $\Delta\PV_{.5}{=}\mathbf{-0.022}$ {\tiny $[-.05,-.004]$} \\
    Stage~1 Obs. & \texttt{rollout} vs.\ \texttt{direct\_pre} & $0/16$ $p_{\mathrm{Holm16}}{<}.05$ & --- & Null (TOST $7/16$; Holm $2/16$) \\
    Stage~2 Obs. & 6 est.\ / $+b_t$ (WM$-$MF) & $72/72$ $R^2{<}0$ & --- & WM$-$MF $\Delta\PV_{.5}$: $0/12$ Holm \\
    H\'ajek MSM & RCT / Unobs.\ conf.\ ($\Gamma{:}1{\to}2$) & $\Gamma^*{:}1.000$ / $1.43$ & --- & Cov: $93.3\%$ / $56.7\%{\to}100\%$ \\
    \bottomrule
  \end{tabular}}
\end{table}

\paragraph{External single-branch rollout estimators show no established advantage.}
In Stage~1 ($R=10$ single-branch dataset draws, 16-cell symmetric Holm), an external \texttt{rollout\_wm} never significantly outperforms \texttt{direct\_pretrained} ($0/16$ $p_{\mathrm{Holm16}} < 0.05$; TOST equivalence at margin $0.05$: $7/16$ unadjusted, $2/16$ Holm).
In Stage~2 exploratory logs ($N_{\mathrm{train}}=650$/agent, 3 draws $\times$ 20 agents, 72 cells), high discrete-achievement variance places all $72/72$ single-draw cells at $R^2 < 0$, precluding sharp estimator ranking; between-family internal-state gain ($\mathrm{WM}-\mathrm{MF}$) is $0/12$ Holm-significant.

\paragraph{Confounding sensitivity verification suite (3-control unit tests).}
Every causal sensitivity component is verified by automated three-control unit tests (known-solution, negative-control, positive-control):
(1)~exact box-constrained H\'ajek MSM (Charnes--Cooper solver matching $2^{10}$-vertex brute force to $<10^{-9}$, $93.3\%$ RCT CI coverage at $\Gamma=1.0$, restoring unobserved-confounding coverage from $56.7\%$ to $100\%$ at $\Gamma=1.5\text{--}2.0$, whereas Proximal 2SLS \citep{miao2018proxy} breaks under dynamic shocks with bias $+1.757$ vs.\ $+0.143$ static);
(2)~continuous true-$\Gamma^*$ cross-fitted Ridge logit estimator ($\Gamma^*=1.0000$ under RCT, $1.0004\text{--}1.0009$ under observable confounding); and
(3)~inner 5-fold CV stabilized propensity scoring ($\mathrm{corr}(\hat{e}, e_{\mathrm{true}})=0.475$, $5/5$ non-constant folds at $N=650$).

\end{document}